\documentclass[conference]{IEEEtran}
\usepackage{times}

\usepackage[numbers]{natbib}
\usepackage{multicol}

\usepackage{amsmath,amssymb,amsfonts,amstext}
\usepackage{bm}
\usepackage{graphicx}
\usepackage[ruled,linesnumbered,noend]{algorithm2e}
\SetAlFnt{\small}
\SetAlCapFnt{\small}
\usepackage{array}
\usepackage{multirow}
\usepackage{booktabs}
\usepackage{url}
\usepackage[bookmarks=true]{hyperref}
\usepackage{lipsum}
\usepackage{etoolbox}

\usepackage[table,xcdraw]{xcolor}

\usepackage{siunitx}
\usepackage{microtype}

\usepackage{amsthm}

\makeatletter
\patchcmd{\@algocf@start}{-1.5em}{0pt}{}{}
\makeatother
\SetArgSty{textup}
\SetKw{Continue}{continue}
\SetKw{Break}{break}

\makeatletter
\apptocmd{\@lbibitem}{\looseness=-1\relax}{}{}
\makeatother

\usepackage{xparse}

\let\originalleft\left
\let\originalright\right
\renewcommand{\left}{\mathopen{}\mathclose\bgroup\originalleft}
\renewcommand{\right}{\aftergroup\egroup\originalright}

\NewDocumentCommand\Set{m}{ \left\{#1\right\} }

\NewDocumentCommand\bbm{}{ \begin{bmatrix} }
\NewDocumentCommand\ebm{}{ \end{bmatrix} }
\NewDocumentCommand\T{}{\mathsf{T}}

\NewDocumentCommand\Vector{m}{ \boldsymbol{\mathbf{#1}} }

\NewDocumentCommand\Matrix{m}{ \bm{\mathbf{#1}} }

\NewDocumentCommand\Transpose{m}{ \left.{#1}\right.^\T }

\NewDocumentCommand\Zero{}{ \Matrix{0} }

\NewDocumentCommand\LieGroupSE{m}{ \mathrm{SE}(#1) }

\NewDocumentCommand\Vertices{}{ \mathcal{V} }
\NewDocumentCommand\Edges{}{ \mathcal{E} }

\NewDocumentCommand\ConfigSpace{}{ \mathcal{Q} }
\NewDocumentCommand\Config{}{ \Vector{q} }
\NewDocumentCommand\Constraint{m}{ g_{#1} }

\NewDocumentCommand\Goal{}{ \ConfigSpace_{\mathrm{goal}} }
\NewDocumentCommand\Feasible{}{ \mathcal{Q}_{\mathrm{free}} }
\NewDocumentCommand\Catalog{}{ \mathcal{I} }
\NewDocumentCommand\Active{}{ A }
\NewDocumentCommand\Stratum{m}{ \mathcal{S}_{#1} }
\NewDocumentCommand\Closure{m}{ \operatorname{cl}\left(#1\right) }
\NewDocumentCommand\Jac{m}{ \Matrix{J}_{#1} }

\NewDocumentCommand\Mode{}{ \xi }
\NewDocumentCommand\ModeParam{}{ \Vector{v} }
\NewDocumentCommand\ParamMap{m}{ \Vector{p}_{#1} }
\NewDocumentCommand\ParamSpace{m}{ \mathcal{P}_{#1} }
\NewDocumentCommand\Mech{}{ \Vector{f} }
\NewDocumentCommand\Leaf{mm}{ \mathcal{L}_{#1,#2} }
\NewDocumentCommand\Unact{}{ \Config_{\mathrm{u}} }
\NewDocumentCommand\Act{}{ \Config_{\mathrm{a}} }
\NewDocumentCommand\UnactDot{}{ \dot{\Config}_{\mathrm{u}} }
\NewDocumentCommand\ActDot{}{ \dot{\Config}_{\mathrm{a}} }
\NewDocumentCommand\Hybrid{}{ \sigma }

\NewDocumentCommand\Tree{}{ \mathcal{T} }
\NewDocumentCommand\Reach{m}{ \mathcal{R}(#1) }
\NewDocumentCommand\GoalStates{}{ \mathcal{X}_{\mathrm{goal}} }

\begin{document}

\title{Discrete--Continuous Planning on\\ Stratified Configuration Spaces}

\author{\authorblockN{Phone Thiha Kyaw and Jonathan Kelly}
\authorblockA{Space \& Terrestrial Autonomous Robotic Systems (STARS) Laboratory\\
University of Toronto Institute for Aerospace Studies (UTIAS), Toronto, Canada\\
\texttt{\{phone.thiha,jonathan.kelly\}@robotics.utias.utoronto.ca}}}

\makeatletter
\let\@oldmaketitle\@maketitle
\renewcommand{\@maketitle}{\@oldmaketitle
  \begin{minipage}{\textwidth}
  \centering
  \vspace{2mm}
  \includegraphics[width=0.9\textwidth]{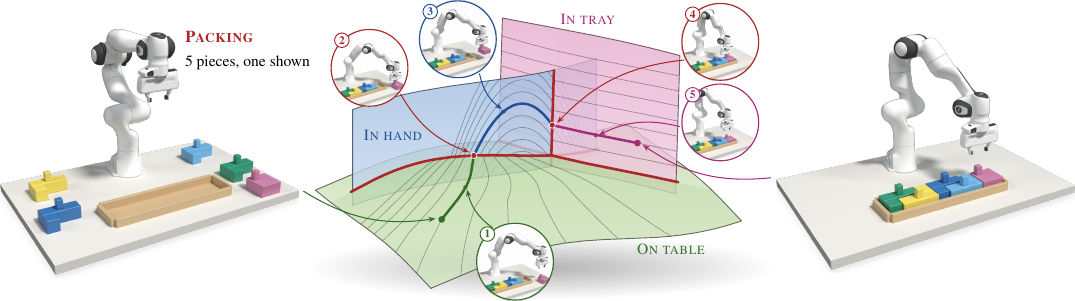}
  \def\@captype{figure}
  \vspace{-2mm}
  \caption{%
  In task and motion planning problems such as packing, the robot--environment configurations with a piece on the table, in the hand, or in the tray lie on smooth manifolds of varying dimension, called strata, each defined by a set of active constraints.
  Grasping and placing the piece are therefore discrete decisions at which the path passes between neighbouring strata.
  Given only the constraints and the mechanics of such a problem, our planner discovers these discrete decisions and the continuous motions between them through search, without requiring any domain-specific modes, symbolic operators, or samplers.
  }
  \label{fig:teaser}
  \end{minipage}
  \vspace{-2mm}
}
\makeatother

\maketitle
\setcounter{figure}{1}

\begin{abstract}
\looseness=-1
In multi-modal, or discrete--continuous, planning problems, a robot alternates between making discrete decisions and executing continuous motions.
Each discrete decision makes or breaks a constraint, for example when a foot touches or lifts off the ground, thereby changing how the robot can move.
Existing planners obtain the set of possible decisions from an abstraction written for each domain, such as modes and transitions, symbolic operators, or convex regions.
Even within a single domain, this set is difficult to specify in advance because the number of possible decisions grows combinatorially with the number of constraints.
We show that the set of discrete decisions can instead be derived directly from the constraints of the planning problem.
The configuration space can be shown to admit a stratification into smooth manifolds, called strata, on each of which the set of active constraints is constant.
A discrete decision therefore corresponds to a transition between neighbouring strata.
Based on this geometric perspective, we present a sampling-based planner that, given only the constraints and the mechanics of a problem, discovers the strata and the transitions between them by interleaving discrete decisions with continuous motions during the search.
In preliminary experiments, the planner solves benchmark problems from both contact-rich manipulation and task and motion planning without domain-specific modes, symbolic operators, or specialized samplers.
By planning discrete decisions and continuous motions together, we obtain solution paths that are feasible by construction, without having to refine these decisions after their motions turn out to violate geometric or physical constraints.

\end{abstract}

\IEEEpeerreviewmaketitle

\section{Introduction}
\label{sec:introduction}

Many robot tasks involve a sequence of discrete decisions interleaved with continuous motions.
Examples include the foot placements of a legged robot climbing stairs, the grasps and releases of a manipulator rearranging objects, and the fingertip contacts of a dexterous hand manipulating an object.
Each of these decisions makes or breaks some of the constraints that determine how the robot can move, such as the contact between a foot and a stair.
Planning for such multi-modal, or discrete--continuous, problems therefore requires choosing the decisions and the motions together~\cite{hauser2010multi,garrett2021integrated}.

\looseness=-1
Existing planners obtain the discrete structure of a task from an abstraction specified for each domain, such as modes and transitions~\cite{hauser2010multi,kingston2023scaling}, symbolic operators~\cite{garrett2021integrated,toussaint2015lgp,guo2025castl}, convex regions~\cite{deits2014footstep,morozov2026mixed}, or contact modes enumerated during the search~\cite{cheng2021contact,cheng2022contact}.
A planner designed for one domain therefore does not apply directly to another without a new abstraction.
More importantly, even within one domain, the possible discrete decisions are difficult to specify in advance, because their number grows combinatorially with the number of constraints~\cite{kingston2023scaling}.

\looseness=-1
In this paper, we show that these discrete decisions can instead be derived from the constraints of the task.
The configurations with the same active constraints, for example the same feet on the ground, form a smooth manifold called a \emph{stratum} (plural \emph{strata}).
The strata partition the feasible configurations and vary in dimension since active constraints remove degrees of freedom.
A configuration space partitioned in this way is called a stratified configuration space~\cite{goodwine2002motion}.
A discrete decision, such as grasping or releasing an object, moves the configuration to a neighbouring stratum, so the transitions available at a configuration depend only on its active and nearly active constraints.
A planner can therefore identify these transitions \emph{during} the search instead of receiving them as input.

We present a sampling-based planner that, given only the constraints and the mechanics of the task (kinematic or quasi-static), discovers the strata and the transitions between them during the search.
The planner alternates between moving within a stratum and then making or breaking a constraint to move to a neighbouring stratum, so discrete and continuous planning are interleaved within a single search.
Its solution paths are therefore feasible by construction, unlike a sequence of decisions chosen in advance, which may not be feasible for the robot to execute.
Our formulation also extends recent work that identifies contact modes with strata~\cite{kyaw2026contact} to general inequality constraints and to tasks beyond contact.

Our main contributions are as follows.
\begin{itemize}
  \looseness=-1
  \item We formulate discrete--continuous planning as a search over a stratified configuration space whose strata and their boundaries, defined by a finite set of inequality constraints, determine the modes and mode transitions of the task.
  \item We present a sampling-based planner that discovers strata and the transitions between them during the search.
  \item We show in preliminary experiments that the constraints and the mechanics of a task are sufficient for our planner to solve benchmark problems in both contact-rich manipulation and task and motion planning, for which existing planners additionally require domain-specific abstractions.
\end{itemize}

\section{Related Work}
\label{sec:related-work}

Multi-modal planners describe each mode by a set of constraints imposed on the configuration, such as a fixed grasp or placement, and search over modes and transitions specified for each task~\cite{hauser2010multi}.
\citet{vegabrown2020asymptotically} plan over a union of manifolds without a hand-coded symbolic abstraction, but their planner requires domain-specific samplers and a subroutine that returns the modes of a configuration.
Kingston et al. model the modes that differ only in a continuous parameter, such as the grasp position along a handrail, as the leaves of a foliation called a mode family~\cite{kingston2023scaling}.
Their planner samples transitions by projection and therefore does not require samplers designed for each domain.
Our strata have a similar structure, since a stratum corresponds to a mode family and its leaves correspond to modes.
The mode families and the transitions between them, however, are inputs to their planner, given as a transition graph or as a symbolic domain~\cite{kingston2023scaling}.

\looseness=-1
Goodwine and Burdick developed motion planning for kinematic systems whose configuration spaces are stratified, with applications to legged locomotion and finger gaiting~\cite{goodwine2002motion}.
More recently, stratified configuration spaces were applied to sampling-based planning for contact-rich manipulation~\cite{kyaw2026contact}.
The approaches above either take the modes and transitions of a task as input or are restricted to contact constraints.
In our formulation, the strata and their adjacency follow from a finite set of general inequality constraints, which describe contacts, grasps, placements, and other requirements of a task.

\section{Problem Formulation}
\label{sec:formulation}

\subsection{Constraints and Strata}
\label{sec:strata}

Let $\ConfigSpace$ be the $n$-dimensional configuration space of a robot and its environment, with configurations $\Config \in \ConfigSpace$.
We describe the feasible configurations of a task by constraints $\Constraint{i}(\Config) \ge 0$ for $i$ in a finite index set $\Catalog$, where each function $\Constraint{i}$ is smooth near its zero set.\footnote{Unlike an equality~\cite{hauser2010multi,kingston2023scaling}, an inequality also describes configurations away from its zero set, and its function measures how close a configuration is to this set; the modes and transitions thus follow directly from the constraints.}
These constraints define the feasible set $\Feasible = \Set{\Config \in \ConfigSpace \mid \Constraint{i}(\Config) \ge 0 \;\, \forall i \in \Catalog}$.
A constraint is \emph{active} at $\Config$ when $\Constraint{i}(\Config) = 0$, and the active constraints form the \emph{active set} $\Active(\Config) = \Set{i \in \Catalog \mid \Constraint{i}(\Config) = 0}$.
For each subset $\Active \subseteq \Catalog$, the feasible configurations whose active set is $\Active$ form the stratum
\begin{equation}
\label{eq:stratum}
\Stratum{\Active} = \Set{\Config \in \Feasible \mid \Constraint{i}(\Config) = 0 \ \forall i \in \Active, \ \Constraint{j}(\Config) > 0 \ \forall j \notin \Active}.
\end{equation}
Since every feasible configuration has a single active set, the strata are disjoint and cover $\Feasible$.

Let $\Jac{\Active}(\Config)$ be the Jacobian of the constraints in $\Active$, whose rows, in local coordinates, are the gradients $\Transpose{\nabla \Constraint{i}(\Config)}$ for $i \in \Active$.
We assume that $\Jac{\Active}$ has constant rank in a neighbourhood of $\Stratum{\Active}$, so that $\Stratum{\Active}$ is a smooth submanifold of dimension $n - \operatorname{rank}(\Jac{\Active})$~\cite{lee2012introduction}.
This assumption allows the rank to be smaller than the number of active constraints.
For example, with a contact constraint at each corner, a box resting flat on a table has four active constraints that fix only its height and two tilt angles, so its stratum has dimension $n - 3$.

\begin{figure}[t]
\centering
\includegraphics[width=0.55\columnwidth]{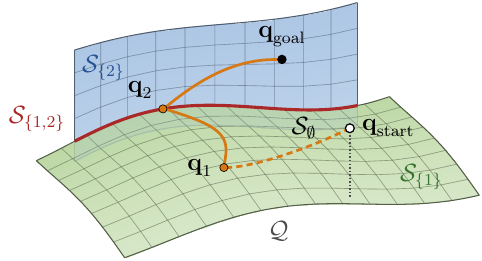}
\vspace{-3mm}
\caption{
Two constraints, $\Constraint{1} \ge 0$ and $\Constraint{2} \ge 0$, stratify a three-dimensional configuration space $\ConfigSpace$.
}
\label{fig:concept}
\end{figure}
Since the constraint functions $\Constraint{i}$ are continuous, the closure of $\Stratum{\Active}$ satisfies $\Closure{\Stratum{\Active}} \subseteq \bigcup_{B \supseteq \Active} \Stratum{B}$, the union of the strata where the constraints in $\Active$, and possibly others, are active.
As a result, a continuous path can pass from one stratum to another only at configurations in the closures of both strata.
There, we say that the motion along the path \emph{makes} constraint $j$ if $j$ becomes active and \emph{breaks} constraint $i$ if $i$ becomes inactive (Fig.~\ref{fig:concept}).

\subsection{Modes and Leaves}
\label{sec:modes}

\begin{figure}[t]
\centering
\includegraphics[width=0.77\columnwidth]{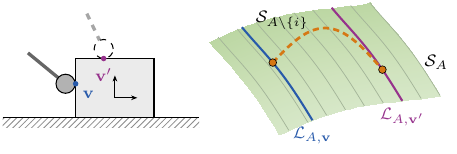}
\vspace{-4mm}
\caption{
Leaves and modes of one stratum.
(Left) A finger touches a box at the point $\ModeParam$, expressed in the frame of the box; the same finger can also touch it at $\ModeParam'$.
(Right) In the stratum $\Stratum{\Active}$ where the finger and the floor touch the box, the contact point of the finger defines one leaf for each value.
}
\label{fig:modes}
\end{figure}

\looseness=-1
Certain constraints are parameterized by continuous values while they are active, such as the pose of the object relative to the gripper in a grasp or the contact point on each body in a sticking contact.
We describe this parameterization by a map $\ParamMap{i} \colon \ConfigSpace \to \ParamSpace{i}$, where $\ParamSpace{i}$ is the space of parameter values of constraint $i$, for example $\LieGroupSE{3}$ for a grasp.
A constraint $i$ with a parameter fixes the value $\ModeParam_i \in \ParamSpace{i}$ of its parameter when it becomes active, and the motion maintains $\ParamMap{i}(\Config) = \ModeParam_i$ until it breaks the constraint or changes the value while the constraint is active.
Let $\Active_{\mathrm{par}} \subseteq \Active$ contain the active constraints that have a parameter, and let $\ModeParam = (\ModeParam_i)_{i \in \Active_{\mathrm{par}}}$ collect their values.
The configurations of $\Stratum{\Active}$ with these values form the leaf
\begin{equation}
\label{eq:leaf}
\Leaf{\Active}{\ModeParam} = \Set{\Config \in \Stratum{\Active} \mid \ParamMap{i}(\Config) = \ModeParam_i \;\, \forall i \in \Active_{\mathrm{par}}}.
\end{equation}
Since each configuration of $\Stratum{\Active}$ lies on the leaf defined by the parameter values of the active constraints at that configuration, and different values give disjoint leaves, the leaves partition the stratum.
Where the Jacobian of the active constraints together with their parameter maps has constant rank, this partition is a foliation, called a mode family~\cite{kingston2023scaling}.
We define a \emph{mode} $\Mode = (\Active, \ModeParam)$ as a stratum together with the parameter values of its active constraints.
If no active constraint is parameterized, $\ModeParam$ is empty and the mode is the stratum itself.
For example, the configurations where a finger touches an object at a point $\ModeParam$ or at another point $\ModeParam'$ lie in the same stratum but in two different modes, which correspond to two leaves (Fig.~\ref{fig:modes}).
If the finger cannot slide, a path between the two leaves breaks constraint $i$, moves in $\Stratum{\Active \setminus \{i\}}$, and makes constraint $i$ again at $\ModeParam'$.

\subsection{Mechanics and Transitions}
\label{sec:mechanics}

\looseness=-1
We split each configuration $\Config = (\Act, \Unact)$ into actuated coordinates $\Act$, such as joint angles, and unactuated coordinates $\Unact$, such as object poses.
The unactuated coordinates change according to the mechanics of the task in the current mode $\Mode$,
\begin{equation}
\label{eq:mechanics}
\UnactDot = \Mech_{\Mode}(\Config, \ActDot),
\end{equation}
where the map $\Mech_{\Mode}$ is undefined if every motion of the unactuated coordinates is inconsistent with $\ActDot$, for example when the robot pushes an object against a fixed obstacle.
Under \emph{kinematic} mechanics, $\Unact$ change when the active constraints and their parameter values couple these coordinates to the actuated ones, as for an object in a grasp, and remain fixed when decoupled, as for an object on a table.
Under \emph{quasi-static} mechanics, inertia is negligible, and $\Unact$ change such that the contact forces, including those from the robot, balance gravity~\cite{mason2001mechanics}.
A configuration is \emph{at rest} if $\Mech_{\Mode}(\Config, \Zero) = \Zero$, that is, if $\Unact$ remain fixed when the robot stops, for example when a released object rests on a support.

\looseness=-1
A \emph{transition} is a change from a mode $\Mode = (\Active, \ModeParam)$ to a mode $\Mode' = (\Active', \ModeParam')$ at which the active set grows ($\Active \subset \Active'$) or shrinks ($\Active' \subset \Active$).
As in hybrid control~\cite{branicky1998unified}, we distinguish controlled and autonomous transitions.
A transition is \emph{controlled} when the robot makes or breaks a constraint, such as a grasp, a foothold, or a fingertip contact, by moving its actuated coordinates.
A transition is \emph{autonomous} when the motion of the unactuated coordinates under the mechanics~\eqref{eq:mechanics} makes or breaks a constraint, for example when a pushed box pivots about an edge until another face touches the table.
In both cases, a path from $\Mode$ to $\Mode'$ passes through a \emph{transition configuration}~\cite{hauser2010multi,kingston2023scaling}
\begin{equation}
\label{eq:transition}
\Config_{\mathrm{t}} \in \Closure{\Leaf{\Active}{\ModeParam}} \cap \Closure{\Leaf{\Active'}{\ModeParam'}},
\end{equation}
which lies in the stratum with the larger active set.

\subsection{Problem Statement}
\label{sec:problem}

\looseness=-1
A \emph{hybrid path} $\Hybrid$ is a sequence of segments $\Hybrid_1, \dots, \Hybrid_K$, where each segment is a continuous, piecewise smooth path $\Hybrid_k \colon [0, 1] \to \Feasible$ with $\Hybrid_k(0) = \Hybrid_{k-1}(1)$ for $k > 1$.
Each segment $\Hybrid_k$ has a mode $\Mode_k = (\Active_k, \ModeParam_k)$, and its interior points lie on the leaf $\Leaf{\Active_k}{\ModeParam_k}$.
For $k < K$, the mode change from $\Mode_k$ to $\Mode_{k+1}$ is a transition, and by continuity the common endpoint $\Hybrid_k(1) = \Hybrid_{k+1}(0)$ lies in the closure of both leaves and is therefore a transition configuration in~\eqref{eq:transition}.
Along each segment $\Hybrid_k$, the unactuated coordinates follow the mechanics~\eqref{eq:mechanics} with $\Mode = \Mode_k$, and both endpoints are at rest in $\Mode_k$.
Each transition configuration is therefore at rest in the modes before and after the transition.

\looseness=-1
Given the constraints $\Constraint{i}$, the parameter maps $\ParamMap{i}$, the mechanics~\eqref{eq:mechanics}, a start configuration $\Config_{\mathrm{start}} \in \Feasible$, and a goal region $\Goal \subseteq \Feasible$, we seek a feasible hybrid path $\Hybrid' \in \Sigma$ with
\begin{equation}
\label{eq:problem}
\begin{split}
\Hybrid' \in \Big\{ \Hybrid \in \Sigma \;\Big|\;
& \Hybrid_1(0) = \Config_{\mathrm{start}}, \ \Hybrid_K(1) \in \Goal, \\[-3pt]
& \forall k \le K, \ \forall s \in (0, 1), \ \Hybrid_k(s) \in \Leaf{\Active_k}{\ModeParam_k} \Big\},
\end{split}
\end{equation}
where $\Sigma$ is the set of hybrid paths.
Unlike in multi-modal planning~\cite{hauser2010multi,kingston2023scaling}, the strata, the modes, and the transitions are not given in advance, and a planner for the problem in~\eqref{eq:problem} has to find them during the search.

\section{Planning Over Strata}
\label{sec:method}

\looseness=-1
We now present a randomized sampling-based planner that solves the problem in~\eqref{eq:problem} by growing a tree over strata, in the same way that RRT grows a tree in a configuration space~\cite{lavalle2001randomized}.
Our planner is based on the observation that the transitions available at a configuration depend only on the constraints near it, so the planner can change modes during the search by evaluating these constraints.
The full pseudocode is given in Algs.~\ref{algo:plan}--\ref{algo:connect}.

\begin{algorithm}[t]
\caption{Planning over strata ($\Config_{\mathrm{start}}$, $\Goal$)}
\label{algo:plan}
\DontPrintSemicolon
\SetFuncSty{textsc}
\SetKwFunction{GoalSamples}{GoalSamples}
\SetKwFunction{SampleUniform}{Sample}
\SetKwFunction{SampleConstraints}{SampleConstraints}
\SetKwFunction{PathTo}{Path}
\SetKwFunction{Project}{Project}
\SetKwFunction{Select}{Select}
\SetKwFunction{Extend}{Extend}
\SetKwFunction{GoalConnect}{GoalConnect}
$\Vertices \gets \Set{(\Config_{\mathrm{start}}, \Mode_{\mathrm{start}})}$, $\Edges \gets \emptyset$, $\Tree \gets (\Vertices, \Edges)$\;\nllabel{line:init-tree}
$\GoalStates \gets \GoalSamples{$\Goal$}$\;\nllabel{line:init}
\While{time remains}{
  \lIf{$\mathrm{rand}() < p_{\mathrm{goal}}$}{$x_{\mathrm{t}} \gets \SampleUniform{$\GoalStates$}$\nllabel{line:goal-if}}
  \Else{
    \eIf{$\mathrm{rand}() < p_{\mathrm{reached}}$}{\nllabel{line:reached-if}
      $\Active \gets \SampleUniform{$\Set{\Active \mid \Config \in \Stratum{\Active},\, (\Config, \Mode) \in \Vertices}$}$\;\nllabel{line:stratum-target}
    }{
      $\Active \gets \SampleConstraints{$\Catalog$}$\;
    }
    $x_{\mathrm{t}} \gets \Project{\SampleUniform{$\ConfigSpace$}, $\Stratum{\Active}$}$\;\nllabel{line:project-target}
    \lIf{$x_{\mathrm{t}} = \emptyset$}{\Continue}\nllabel{line:skip-target}
  }
  $x_{\mathrm{nearest}} \gets \Select{$\Tree$, $x_{\mathrm{t}}$}$\;\nllabel{line:select}
  \If{$x_{\mathrm{t}} \in \GoalStates$}{\nllabel{line:connect-goal}
    $x_{\mathrm{nearest}} \gets \GoalConnect{$\Tree$, $x_{\mathrm{nearest}}$, $x_{\mathrm{t}}$}$\;\nllabel{line:connect-goal-end}
  }
  $x_{\mathrm{new}} \gets \Extend{$\Tree$, $x_{\mathrm{nearest}}$, $x_{\mathrm{t}}$}$\;\nllabel{line:extend}
  \If{$\Reach{x_{\mathrm{new}}} \neq \Reach{x_{\mathrm{nearest}}}$}{\nllabel{line:connect-new}
    \lIf{$x_{\mathrm{t}} \notin \GoalStates$}{$x_{\mathrm{t}} \gets \SampleUniform{$\GoalStates$}$}
    \GoalConnect{$\Tree$, $x_{\mathrm{new}}$, $x_{\mathrm{t}}$}\;\nllabel{line:connect-new-end}
  }
  \lIf{$\exists\, (\Config, \Mode) \in \Vertices : \Config \in \Goal$}{\Return \PathTo{$\Tree$}\nllabel{line:return}}
}
\Return failure\;
\end{algorithm}

\subsection{Search Over Strata}

\looseness=-1
Alg.~\ref{algo:plan} grows a tree $\Tree\!=\!(\Vertices, \Edges)$ from the start, with a set of vertices $\Vertices$ and directed edges $\Edges \subseteq \Vertices \times \Vertices$.
Each vertex $x = (\Config, \Mode) \in \Vertices$ is a pair of a configuration and a mode.
Each edge $(x, x') \in \Edges$ is a motion from $\Config$ to $\Config'$ that stays inside the leaf of $\Mode$ when $\Mode = \Mode'$, and when $\Mode \neq \Mode'$, the edge is a transition that makes a constraint at $\Config'$ or breaks one at $\Config$.
In each iteration, the planner chooses a target, selects a vertex $x_{\mathrm{nearest}}$ of $\Tree$, extends this vertex toward the target, and may attempt to connect the tree to the goal region.
To check whether an extension makes progress, the planner groups the vertices by their reachable sets, where the reachable set $\Reach{x}$ of a vertex $x$ contains the configurations reachable from $\Config$ by motions inside its leaf under the mechanics of $\Mode$.
An extension is said to make progress when it ends at a vertex $x_{\mathrm{new}}$ with $\Reach{x_{\mathrm{new}}} \neq \Reach{x_{\mathrm{nearest}}}$.

\textit{Targets.}
With probability $p_{\mathrm{goal}}$, the target $x_{\mathrm{t}}$ of an iteration is a goal sample, one of a few configurations in the goal region computed at the start (Alg.~\ref{algo:plan}, Lines~\ref{line:init} and~\ref{line:goal-if}).
Otherwise, the target is a uniform sample of $\ConfigSpace$ projected onto a stratum that already contains vertices of $\Tree$ or onto the stratum of one or two random constraints (Alg.~\ref{algo:plan}, Lines~\ref{line:reached-if}--\ref{line:project-target}; Sec.~\ref{subsec:projection}).
The first choice spreads the tree over the existing explored areas of strata, and the second directs the tree toward new strata.

\begin{figure}[t]
\centering
\includegraphics[width=\columnwidth]{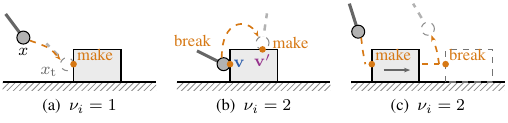}
\vspace{-8mm}
\caption{
Transition counts of one constraint in the nearest vertex selection process.
The constraint $i$ is the finger--box contact from a vertex $x$ (solid) to a target $x_{\mathrm{t}}$ (dashed).
(a) The finger makes the contact.
(b) The finger breaks the contact at $\ModeParam$ and makes it again at $\ModeParam'$.
(c) The contact is inactive at both $x$ and $x_{\mathrm{t}}$, but the finger must make and break the contact to push the box.
}
\label{fig:selection}
\end{figure}

\looseness=-1
\textit{Nearest vertex selection.}
RRT extends the vertex with the smallest distance to the target.
Over strata, however, a vertex that is close to the target may still be separated from it by many transitions.
The planner therefore selects the vertex with the fewest estimated transitions to the target and breaks ties by the distance to the target (Alg.~\ref{algo:plan}, Line~\ref{line:select}),
\begin{equation}
\label{eq:select}
x_{\mathrm{nearest}} = \operatorname*{arg\,min}_{x \in \Vertices} \sum_{i \in \Catalog} \nu_i(x, x_{\mathrm{t}}).
\end{equation}
For each constraint $i$, the count $\nu_i(x, x_{\mathrm{t}})$ is the number of transitions required to connect a path from $x$ to $x_{\mathrm{t}}$.
A constraint that is active in only one of the modes of $x$ and $x_{\mathrm{t}}$ requires one transition (Fig.~\ref{fig:selection}a).
A constraint requires two transitions when its parameter value must change (Fig.~\ref{fig:selection}b) or when it must be made and later broken to change unactuated coordinates that remain fixed in both modes (Fig.~\ref{fig:selection}c).
This estimate is not necessarily admissible, since we count transitions once per constraint, but a transition can make or break several constraints simultaneously.

\looseness=-1
\textit{Extension and goal connection.}
From $x_{\mathrm{nearest}}$, \textsc{Extend} (Alg.~\ref{algo:extend}, Sec.~\ref{subsec:extend}) interleaves motions inside a leaf toward the target with transitions where these motions stop (Alg.~\ref{algo:plan}, Line~\ref{line:extend}).
The extension ends at the new vertex $x_{\mathrm{new}}$ when it no longer moves closer to the target.
When the target is a goal sample, \textsc{GoalConnect} (Alg.~\ref{algo:connect}, Sec.~\ref{subsec:goal}) first moves from $x_{\mathrm{nearest}}$ toward this sample inside the reachable set of $x_{\mathrm{nearest}}$, and the extension starts where this motion stops (Alg.~\ref{algo:plan}, Lines~\ref{line:connect-goal} and~\ref{line:connect-goal-end}).
After an extension that makes progress, the planner also runs \textsc{GoalConnect} from $x_{\mathrm{new}}$ toward the goal sample of the iteration, or toward a random goal sample when the target is not a goal sample (Alg.~\ref{algo:plan}, Lines~\ref{line:connect-new}--\ref{line:connect-new-end}).

\subsection{Projection Onto Strata}
\label{subsec:projection}

\looseness=-1
Since the strata with active constraints often have measure zero in $\ConfigSpace$, the planner obtains configurations on them by projection with damped Gauss--Newton iterations~\cite{kingston2018sampling}.
Given an initial configuration $\Config_0$ and a mode $\Mode = (\Active, \ModeParam)$, the projection finds a configuration $\Config$ on $\Stratum{\Active}$ near $\Config_0$ that satisfies
\begin{subequations}
\label{eq:projection}
\begin{alignat}{2}
\Constraint{i}(\Config) &= 0, &\quad& i \in \Active, \label{eq:proj-zero}\\
\ParamMap{i}(\Config) &= \ModeParam_i, && i \in \Active_{\mathrm{par}}, \label{eq:proj-param}\\
\Constraint{j}(\Config) &= \delta, && j \notin \Active \text{ with } \Constraint{j}(\Config) < \delta, \label{eq:proj-push}
\end{alignat}
\end{subequations}
for a small constant $\delta > 0$.
Since Gauss--Newton iterations cannot enforce the inequalities $\Constraint{j}(\Config) > 0$ of $\Stratum{\Active}$ directly, the planner therefore keeps each constraint $j \notin \Active$ inactive by replacing its inequality with the equality~\eqref{eq:proj-push} when $\Constraint{j}$ drops below $\delta$ during the iterations.
When the iterations do not converge, the planner discards the projection (Alg.~\ref{algo:plan}, Lines~\ref{line:project-target} and~\ref{line:skip-target}).

\looseness=-1
The planner obtains both targets and goal samples by projecting uniform samples of $\ConfigSpace$.
For a target, it projects onto $\Stratum{\Active}$ without~\eqref{eq:proj-param}, since the parameter values of the target are not known yet, and then records these values as $\ModeParam_i = \ParamMap{i}(\Config)$ at the projected configuration $\Config$.
For the goal samples, the planner writes the coordinates fixed by the goal region, such as the unactuated ones, into uniform samples of $\ConfigSpace$ and projects only the other coordinates onto the stratum of the constraints required by the goal region (Alg.~\ref{algo:plan}, Line~\ref{line:init}).
The goal samples therefore differ in their other coordinates, such as the actuated ones.
Projection is also used during the \textsc{Extend} process of Sec.~\ref{subsec:extend}, where each controlled transition is a projection with the unactuated coordinates fixed, onto $\Stratum{\Active \cup \{j\}}$ to make a constraint $j$ or onto $\Stratum{\Active \setminus \{i\}}$ with $\Constraint{i}(\Config) = \delta$ to break a constraint $i$.

\begin{algorithm}[t]
\caption{\textsc{Extend}($\Tree$, $x$, $x_{\mathrm{t}}$)}
\label{algo:extend}
\DontPrintSemicolon
\SetFuncSty{textsc}
\SetKwFunction{Steer}{Steer}
\SetKwFunction{Transition}{Transition}
\SetKwFunction{Closer}{Closer}
\SetKwFunction{Make}{Make}
\SetKwFunction{Break}{Break}
\SetKwFunction{ChangeMode}{ChangeMode}
\SetKwProg{Fn}{function}{}{}
$\mathcal{U} \gets \Set{\Reach{x}}$\;\nllabel{line:visited-init}
\For{$N_{\mathrm{ext}}$ iterations}{
  $x' \gets \Steer{$x$, $x_{\mathrm{t}}$}$\;\nllabel{line:steer}
  \If{$x' = x$}{\nllabel{line:transition}
    $x' \gets \Transition{$x$, $x_{\mathrm{t}}$}$\;
    \lIf{$x' = \emptyset$ \textbf{or} $\Reach{x'} \in \mathcal{U}$}{\Return $x$}\nllabel{line:visited}
  }
  $\Vertices \gets \Vertices \cup \Set{x'}$, $\Edges \gets \Edges \cup \Set{(x, x')}$, $\mathcal{U} \gets \mathcal{U} \cup \Set{\Reach{x'}}$\;
  \lIf{$x' = x_{\mathrm{t}}$ \textbf{or not} \Closer{$x'$, $x$, $x_{\mathrm{t}}$}}{\Return $x'$}\nllabel{line:closer}
  $x \gets x'$\;
}
\Return $x$\;
\vspace{2pt}
\Fn{\Transition{$x$, $x_{\mathrm{t}}$}}{
  $j \gets \operatorname*{arg\,min}_{j \in \Active_{\mathrm{t}} \setminus \Active} \Constraint{j}(\Config)$\;\nllabel{line:make}
  $i \gets$ random $i \in \Active$ with $i \notin \Active_{\mathrm{t}}$ or $\ModeParam_i \neq \ModeParam_{\mathrm{t},i}$\;\nllabel{line:break-choose}
  $x' \gets \Make{$x$, $j$}$ \textbf{or} $\Break{$x$, $i$}$\;\nllabel{line:break}
  \lIf{$x' = \emptyset$}{$x' \gets \ChangeMode{$x$, $x_{\mathrm{t}}$}$}\nllabel{line:change-mode}
  \Return $x'$\;
}
\end{algorithm}

\subsection{Extension Across Strata}
\label{subsec:extend}

\textsc{Extend} (Alg.~\ref{algo:extend}) moves from a vertex toward the target by \textsc{Steer} and calls \textsc{Transition} only when the motion inside the current leaf stops.
We make this choice since we expect a transition to be useful mainly when the current mode blocks this motion.
The extension ends when it no longer reduces the distance to $\Config_{\mathrm{t}}$ or the number of constraints active in only one of the modes of $x$ and $x_{\mathrm{t}}$ (Alg.~\ref{algo:extend}, Line~\ref{line:closer}).
It also ends when \textsc{Transition} fails or returns to an already visited reachable set, which prevents cycles (Alg.~\ref{algo:extend}, Line~\ref{line:visited}).

\looseness=-1
\textit{Motions and autonomous transitions.}
\textsc{Steer} computes a motion of bounded length from a vertex $x = (\Config, \Mode)$ toward $\Config_{\mathrm{t}}$ inside the leaf of $\Mode$ (Alg.~\ref{algo:extend}, Line~\ref{line:steer}).
Under kinematic mechanics, the leaf already determines how the unactuated coordinates change with the actuated ones, so \textsc{Steer} follows the geodesic toward $\Config_{\mathrm{t}}$ in small steps projected onto the leaf.
Under quasi-static mechanics, the contact forces determine the motion of the unactuated coordinates.
\textsc{Steer} therefore moves the actuated coordinates toward $\Config_{\mathrm{t}}$ and computes the motion of the unactuated ones by a rollout of the mechanics~\eqref{eq:mechanics}.
If a constraint is made or broken during the rollout, this change is an autonomous transition into another stratum, where \textsc{Steer} continues the rollout.

\looseness=-1
\textit{Controlled transitions.}
When \textsc{Steer} does not move, \textsc{Transition} tries controlled transitions in a fixed order (Alg.~\ref{algo:extend}, Lines~\ref{line:transition}--\ref{line:visited}).
Following our insight that transitions depend only on nearby constraints, we use the target $x_{\mathrm{t}}$ to choose which constraint near $x$ to make or break, without enumerating the neighbouring strata.
\textsc{Transition} first makes a nearly active constraint that is active at $x_{\mathrm{t}}$ but not at $x$, and otherwise breaks a constraint that is active at $x$ but not at $x_{\mathrm{t}}$, or active at both with different parameter values (Alg.~\ref{algo:extend}, Lines~\ref{line:make}--\ref{line:break}; Fig.~\ref{fig:selection}a and~b).

\textit{Mode changes.}
When neither transition succeeds, the mode of $x$ may keep the unactuated coordinates $\Unact$ fixed although they must change, as in Fig.~\ref{fig:selection}c (Alg.~\ref{algo:extend}, Line~\ref{line:change-mode}).
Since a controlled transition keeps these coordinates at rest, \textsc{Transition} samples several new modes by projection with $\Unact$ fixed, and selects the first one from which a short motion inside its leaf moves $\Unact$ toward $\Config_{\mathrm{t}}$.
The planner accepts this mode change only if the next \textsc{Steer} moves $\Unact$ closer to $\Config_{\mathrm{t}}$.

\subsection{Goal Connection}
\label{subsec:goal}

\begin{algorithm}[t]
\caption{\textsc{GoalConnect}($\Tree$, $x$, $x_{\mathrm{goal}}$)}
\label{algo:connect}
\DontPrintSemicolon
\SetFuncSty{textsc}
\SetKwFunction{Project}{Project}
\SetKwFunction{Connect}{Connect}
\SetKwFunction{Make}{Make}
\SetKwFunction{Break}{Break}
\For{$N_{\mathrm{goal}}$ iterations}{
  \For{$i \in \Set{i \in \Active \setminus \Active_{\mathrm{goal}} \mid \partial \Constraint{i} / \partial \Act = \Zero}$}{\nllabel{line:open}
    $x \gets \Break{$x$, $i$}$\;\nllabel{line:open-break}
  }
  $x_{\mathrm{e}} \gets \Project{$x_{\mathrm{goal}}$, $\Reach{x}$}$\;\nllabel{line:endpoint}
  $x' \gets \Connect{$\Tree$, $x$, $x_{\mathrm{e}}$}$\;\nllabel{line:join}
  \lIf{$x' = \emptyset$}{\Return $x$}\nllabel{line:join-fail}
  \lFor{$j \in \Active_{\mathrm{goal}} \setminus \Active'$}{$x' \gets \Make{$x'$, $j$}$}\nllabel{line:required}
  $x \gets x'$\;
}
\Return $x$\;
\end{algorithm}

\looseness=-1
In our problems of interest, the goal region fixes only some coordinates, such as the unactuated ones, while the other coordinates may take any value.
Since a goal sample also has arbitrary values in these other coordinates (Sec.~\ref{subsec:projection}), it generally lies outside the reachable sets of the tree.
As a result, the extensions toward it rarely connect the tree to the goal region.
\textsc{GoalConnect} (Alg.~\ref{algo:connect}) instead connects a vertex to a configuration in its reachable set that matches the goal sample only in the fixed coordinates.
When the goal region also fixes some coordinates of $\Act$, such as a final configuration of the robot, \textsc{GoalConnect} moves them only after $\Unact$ satisfies the goal region, since moving them earlier may break constraints that still couple $\Unact$ to $\Act$.

\looseness=-1
\textit{Connection inside the reachable set.}
\textsc{GoalConnect} creates a new goal sample $x_{\mathrm{e}}$ inside $\Reach{x}$ by projecting $x_{\mathrm{goal}}$ onto $\Reach{x}$ with the fixed coordinates kept at their values in $\Config_{\mathrm{goal}}$ (Alg.~\ref{algo:connect}, Line~\ref{line:endpoint}).
\textsc{Connect} then grows a tree from $x$ and a goal tree back from $x_{\mathrm{e}}$ until the two trees meet, in the style of RRT-Connect~\cite{kuffner2000rrt} (Alg.~\ref{algo:connect}, Line~\ref{line:join}).
Both trees stay inside $\Reach{x}$ and use projected geodesics or rollouts as edges.

\looseness=-1
\textit{Transitions.}
The active constraints at $x$ may also differ from the constraints required by the goal region (Sec.~\ref{subsec:projection}).
\textsc{GoalConnect} first breaks each active constraint that involves only $\Unact$ and is inactive at the goal sample, since such a constraint keeps $\Unact$ away from its goal values inside $\Reach{x}$ (Alg.~\ref{algo:connect}, Lines~\ref{line:open} and~\ref{line:open-break}).
$\Unact$ can then change with $\Act$ through the remaining constraints that couple $\Unact$ to $\Act$.
Finally, the planner makes the required constraints that are still inactive, so that the result satisfies the goal region (Alg.~\ref{algo:connect}, Line~\ref{line:required}).

\section{Preliminary Results and Outlook}
\label{sec:results}

\begin{table}[t]
\centering
\caption{Success rate (\%) and median planning time (\si{\second}) over 10 seeds per problem on a single CPU core.}
\vspace{-2mm}
\label{tab:prelim}
\footnotesize
\setlength{\tabcolsep}{3pt}
\begin{tabular}{@{}lrr@{\hspace{10pt}}lrr@{}}
\toprule
Contact-rich & \% & \si{\second} & TAMP & \% & \si{\second} \\
\midrule
Non-prehensile~\cite{cheng2021contact,cheng2022contact} & 100 & 0.66 & Obstruction2D~\cite{huang2026kinder} & 100 & 0.14 \\
In-hand & 100 & 4.5 & Rearrangement~\cite{shen2025differentiable} & 100 & 55 \\
Insertion~\cite{kimble2020benchmarking} & 90 & 13 & Packing~\cite{shen2025differentiable} & 95 & 35 \\
Assembly~\cite{tian2022assemble} & 90 & 35 & Stacking & 100 & 7.1 \\
\bottomrule
\end{tabular}
\end{table}

\looseness=-1
We evaluate our planner on the benchmark problems from contact-rich manipulation and task and motion planning listed in Tab.~\ref{tab:prelim}.
The planners originally evaluated on several of these benchmarks enumerate contact modes~\cite{cheng2021contact,cheng2022contact} or use operators and samplers written for each benchmark~\cite{huang2026kinder,shen2025differentiable}.
In contrast, we run our planner on every problem without modes, operators, or samplers written for it.
Table~\ref{tab:prelim} shows that the planner solves most problems of each benchmark with median planning times below one minute.

\looseness=-1

\looseness=-1
We expect the stratified configuration space and two properties of our planner to explain these results.
In this space, grasps, placements, footholds, and finger contacts are all constraints.
A new requirement, such as keeping a held object upright, therefore becomes one more constraint and does not require changes to the planner.
First, our planner finds the next decision by comparing the active constraints at a sampled configuration and at the current configuration.
By sampling configurations, it implicitly samples discrete decisions and interleaves them with continuous motions, without building the graph of all strata and transitions, which is too large for most complex problems.
Second, since the unactuated objects stay at rest during a mode change, our planner samples new modes when these objects cannot move in the current mode and accepts a mode only if they move toward the sampled configuration (Sec.~\ref{subsec:extend}).
In preliminary experiments on contact-rich problems, our planner solves fewer instances without these mode changes and usually grows larger search trees without this check.

\looseness=-1
More broadly, we believe that the stratified configuration space can provide a common structure for planning complex robot tasks with foundation models, world models, and agentic systems~\cite{zandonati2026generalized}.
Since our approach requires only the constraints and the mechanics of a task, it could directly use constraints generated by vision-language models~\cite{kumar2026open}.
Knowledge of the task or the environment from such models may further improve sample efficiency and execution on real robots.

\bibliographystyle{plainnat}
\bibliography{references}

\end{document}